\documentclass[10pt,letterpaper]{article}
\ifdefined\pdfminorversion\pdfminorversion=7\fi
\usepackage{times}
\usepackage[round,authoryear]{natbib}
\setcitestyle{citesep={;},aysep={,},yysep={;}}
\usepackage{booktabs,amsmath,amssymb,graphicx,xcolor,url}
\usepackage{hyperref}
\definecolor{linkblue}{RGB}{22,75,112}
\hypersetup{pdftitle={GeoAct: Queryable Geometric Representations for Autonomous Driving},
 pdfauthor={Hai Yang, Anqing Jiang, Wenliang Su, Yang Chen, Huiting Wang, Shuo Wang, Yuwen Heng, Nan Li, Hao Sun},
 colorlinks=true,linkcolor=linkblue,citecolor=linkblue,urlcolor=linkblue}
\makeatletter
\renewcommand{\section}{\@startsection{section}{1}{0pt}{-10pt plus 2pt minus 2pt}{5pt plus 1pt}{\large\bfseries\raggedright}}
\renewcommand{\subsection}{\@startsection{subsection}{2}{0pt}{-8pt plus 2pt minus 1pt}{3pt plus 1pt}{\normalsize\bfseries\raggedright}}
\renewcommand{\paragraph}{\@startsection{paragraph}{4}{0pt}{6pt plus 1pt minus 1pt}{-0.55em}{\normalsize\bfseries}}
\makeatother
\title{GeoAct: Queryable Geometric Representations for Autonomous Driving}
\author{Hai Yang, Anqing Jiang, Wenliang Su, Yang Chen, Huiting Wang, Shuo Wang, Yuwen Heng, Nan Li, Hao Sun}
\date{}
\begin{document}
\begin{center}
{\fontsize{18}{21}\selectfont\bfseries GeoAct: Queryable Geometric Representations\\for Autonomous Driving\par}
\vspace{4pt}
{\large Hai Yang\quad Anqing Jiang\quad Wenliang Su\quad Yang Chen\quad Huiting Wang\\[3pt]
Shuo Wang\quad Yuwen Heng\quad Nan Li\quad Hao Sun\par}
{\normalsize Bosch, China\par}
\end{center}

\begin{abstract}
Driving stacks need scene geometry that is metric at inference time and that
downstream modules can read without re-running a reconstruction. We present
GeoAct, a calibration-aware encoder that turns multi-camera image histories into
one shared geometric memory. The memory is read in two ways: densely, by a
DPT-style head predicting per-pixel metric depth and point maps, and sparsely,
by a point query asking where the surface seen at a pixel and time lies at a
requested time. The encoder has about $10^8$ parameters and is trained from
projected LiDAR and monocular pseudo-labels, without distilling a large 3D model.
On the NAVSIM/OpenScene \texttt{test} split it reaches $0.1093$ AbsRel with no
test-time scale alignment, more accurate than GeoX even with a per-scene oracle
scale. Behind a frozen encoder, a trained adapter and DrivoR-based planner reach
$91.78$ PDMS, above a frozen GeoX memory under the same planner budget ($90.83$). Controlled
continuations from one checkpoint reveal a trade-off: dropping dense supervision
improves observed-motion prediction and degrades current-frame geometry. Under
our frozen-transfer protocol, these two variants show no detectable planning
difference.
\end{abstract}

\section{Introduction}

Driving systems need a scene representation that is simultaneously
\emph{metric} (usable in meters without test-time calibration tricks),
\emph{temporal} (aware of what moved), and \emph{queryable} (readable by
downstream modules with heterogeneous interfaces without re-running a
reconstruction). Feed-forward 3D
models~\citep{wang2024dust3r,wang2025vggt} and monocular geometry
models~\citep{yang2024depthanythingv2,wang2024moge,wang2025moge2} have made unposed
reconstruction remarkably strong, but they are typically evaluated up to an
unknown scale and on single or few frames, whereas a driving stack already owns
camera intrinsics, extrinsics, and ego odometry. Conversely, planning-oriented
driving stacks~\citep{hu2023uniad,li2022bevformer} build task-specific
bird's-eye-view features whose geometric fidelity is rarely measured directly.

Recent driving geometry models, including DVGT-2~\citep{zuo2026dvgt2} and
GeoX~\citep{lian2026geox}, reconstruct dense scene geometry from visual inputs.
GeoAct builds on this dense-reconstruction paradigm by adding point-query
geometric supervision to a shared encoder. In addition to reconstructing
per-view geometry, the representation is trained to locate a surface point
specified by an image pixel at a requested time. This introduces explicit
point-level geometric and temporal targets without replacing the dense
supervision or requiring either geometric head in the planning forward pass.

This paper asks a narrow but, we argue, decision-relevant question:

\begin{quote}
\emph{If we build one calibration-aware memory that answers both
dense and sparse geometric queries, how do dense and sparse supervision interact,
and how much of the resulting geometric quality actually reaches a planner?}
\end{quote}

Our contributions are deliberately bounded.

\begin{enumerate}
\item \textbf{Dense geometry learning augmented with point queries.}
A 12-stage self/temporal/cross-view encoder over DINOv3-S/16 tokens produces one
geometric memory $M$ read either by a DPT-style dense geometry head or by
an 8-layer point query head. Query positions and displacements use the fixed
\texttt{ego\_0} frame of the last observed frame, so static points have zero
ground-truth motion; dense depth and XYZ instead use each view's camera frame
(Section~\ref{sec:method}). The encoder is small --- about $10^8$
parameters, comparable to GeoX ($155$M) and an order of magnitude below
VGGT-Omega ($1$B) and DVGT-2 ($1.8$B) --- and is trained from projected LiDAR
and monocular pseudo-labels rather than by distilling one of those models.

\item \textbf{A controlled measurement of the supervision trade-off.} From one
shared initialisation checkpoint, matching token list, optimizer reset, schedule
and sample budget, we continue with both branches (N1), the query branch only
(D0), or the dense branch only (D1). Removing the dense branch improves
moving-point prediction, increasingly with displacement, and reliably degrades
current-frame geometry; removing
the query branch leaves current-frame geometry essentially unchanged
(Section~\ref{sec:tradeoff}).

\item \textbf{A transfer study with an explicit negative result.} Behind a
frozen encoder and an identical adapter and planner recipe, both GeoAct memories
score above a frozen GeoX memory trained with the same planner budget (PDMS $91.78$ and $91.87$ versus
$90.83$, both gaps excluding zero under a Bonferroni-corrected log-clustered
bootstrap), though that reference remains unmatched in input budget. Within our
own matched arms, the same bootstrap over $12146$ tokens does \emph{not} detect
a difference between the geometrically better N1 and the geometrically worse D0
(Section~\ref{sec:planning}). We also show that lower depth error does not buy
higher edge-contrast fidelity (Section~\ref{sec:geometry}).
\end{enumerate}

\section{Related Work}

\paragraph{Feed-forward geometry from images.}
DUSt3R~\citep{wang2024dust3r} and VGGT~\citep{wang2025vggt} regress point maps
directly from unposed images, and monocular
models~\citep{ranftl2022midas,yang2024depthanythingv2,wang2024moge} produce
affine- or scale-invariant geometry from a single view, while
MoGe-2~\citep{wang2025moge2} additionally recovers metric scale. Unposed
reconstructions are usually scored
after an alignment step that consumes ground truth from the evaluated scene.
GeoAct occupies a different point in the design space: because a driving
platform provides intrinsics, extrinsics and odometry, we inject them as
Pl\"ucker rays and predict metric coordinates directly, which removes the
alignment step but also means our numbers are \emph{not} comparable to unposed
methods at equal information. We make that asymmetry explicit in every table.
We use MoGe-2 as an offline dense teacher and projected
LiDAR as metric supervision, and adopt the DPT decoder
topology~\citep{ranftl2021dpt} for the dense read-out. Self-supervised visual pretraining~\citep{oquab2024dinov2,simeoni2025dinov3}
provides the image-tokenizer initialization; GeoAct uses DINOv3-S/16.

\paragraph{Point tracking and 4D correspondence.}
Point-level tracking~\citep{doersch2023tapir,karaev2024cotracker} and its 3D
benchmark~\citep{koppula2024tapvid3d} established the ``query a pixel, get its
trajectory'' interface. D4RT~\citep{zhang2026d4rt} moves this interface into
dynamic 3D reconstruction, answering independent space--time point queries
instead of producing a single dense reconstruction. Our point query head takes
its design directly from D4RT, so \emph{we do not claim the queryable-3D-point
interface itself as a contribution.} What differs is the setting rather than
the output type: queries carry a source camera identity and Pl\"ucker ray from
\emph{known} multi-camera calibration, targets live in a fixed ego frame shared
across cameras and times, supervision is constructed from LiDAR surface points
and annotated rigid box motion in driving scenes, and the
same encoder is simultaneously supervised densely and then transferred to
planning. Our contribution is that surrounding construction and what it
transfers.

\paragraph{Geometric models for driving.}
End-to-end driving stacks~\citep{hu2023uniad,chitta2023transfuser,li2022bevformer}
learn task-specific features whose geometry is rarely measured. A recent line
instead makes geometry the representation: DVGT-2~\citep{zuo2026dvgt2} and
GeoX~\citep{lian2026geox} train a visual-geometry backbone with dense
reconstruction targets and then drive with it on NAVSIM. GeoAct follows this
line and asks what an added point-query objective changes. Because the NAVSIM
PDMS protocol~\citep{dauner2024navsim,caesar2021nuplan} lets us freeze the
encoder and fix the planner, we can compare geometric memories directly; our
negative result in Section~\ref{sec:planning} is specific to that protocol.

\section{Methodology}
\label{sec:method}

\begin{figure}[t]
    \centering
    \includegraphics[width=\linewidth]{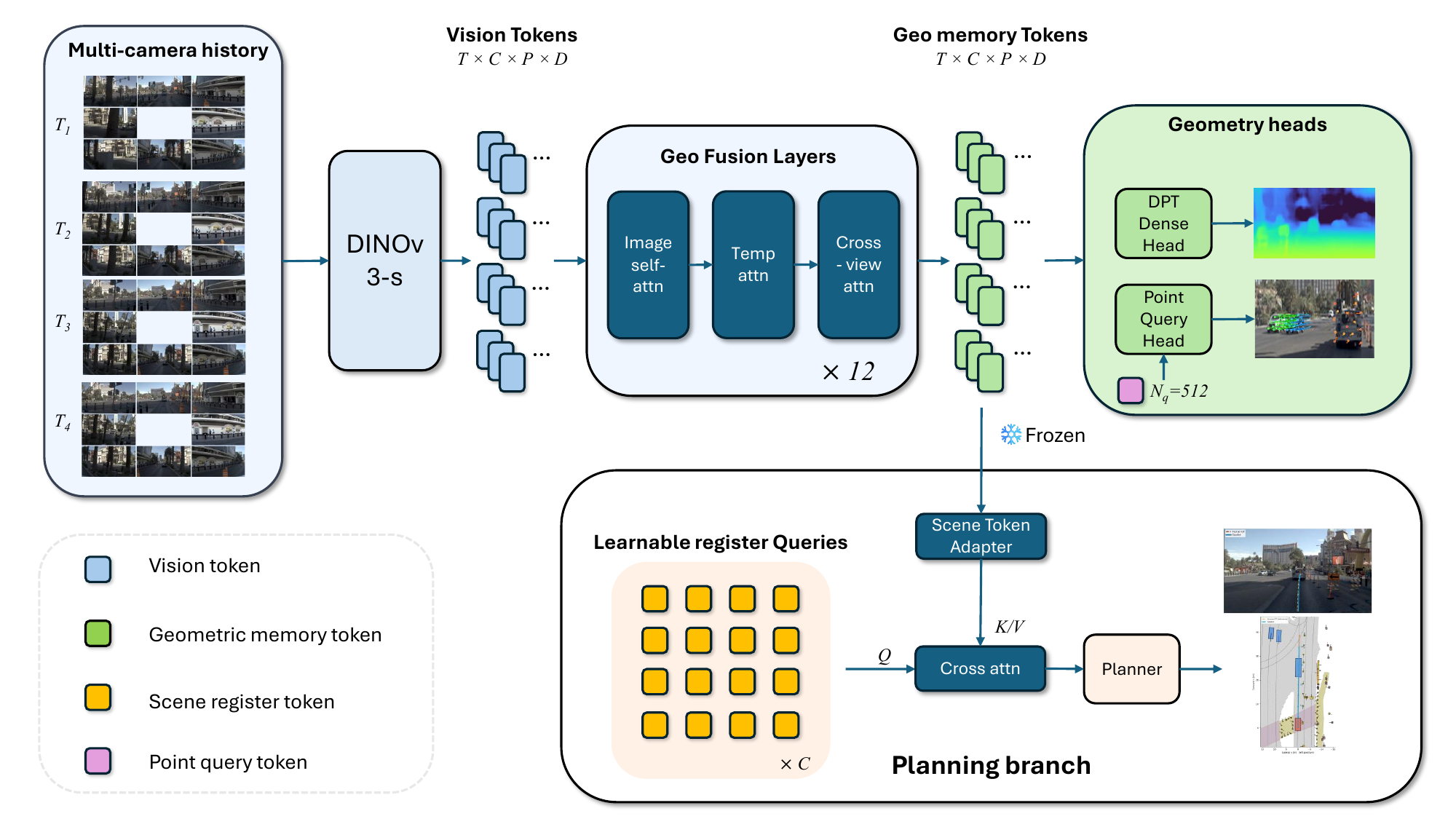}
    \caption{\textbf{Overview of GeoAct.} A calibrated multi-camera history is
    encoded into a shared geometric memory $M$. The dense head reads
    intermediate encoder stages; the point query head reads $M$. Both train the
    encoder. For planning, the encoder is frozen and a scene-token adapter
    compresses $M$ into $128$ tokens for the planner; neither geometric head
    runs on the planning path.}
    \label{fig:method}
\end{figure}

GeoAct (Figure~\ref{fig:method}) trains one encoder with two geometric
read-outs --- a dense head and a point query head --- and then freezes it and
trains a planner on its memory. Section~\ref{sec:encoder} describes the
encoder, Section~\ref{sec:geometry-heads} the two read-outs and their
supervision, and Section~\ref{sec:planner} planning. Parameterisation details
that do not affect the argument are in Appendix~\ref{app:param}.

\subsection{Shared Encoder}
\label{sec:encoder}

The input is $T=4$ frames from $C=8$ cameras at $288\times512$. Each image is
split into $P=576$ patches, and every patch token combines appearance with
where it was seen from:
\begin{equation}
 z_{t,c,p}=\phi(I_{t,c})_p+e_{\mathrm{pos}}(p)+e_{\mathrm{cam}}(c)
 +e_{\mathrm{time}}(\tau_t)+e_{\mathrm{ray}}(\ell_{t,c,p}),
 \label{eq:token-embedding}
\end{equation}
where $\phi$ is DINOv3-S/16~\citep{simeoni2025dinov3} and $\ell_{t,c,p}$ is the
Pl\"ucker ray of the patch centre, computed from known intrinsics, extrinsics
and history ego poses in the ego frame of the latest observation (\texttt{ego\_0}). All terms have
width $D=384$. A 12-stage encoder $\mathcal E$ alternates three attentions per
stage --- within an image, across the $T$ frames at the same patch, and across
the other cameras at the same time --- and outputs
\begin{equation}
 M,\ \{F^{(l)}\}_{l=1}^{12}=\mathcal E(z),\qquad M\in\mathbb R^{TCP\times D},
 \label{eq:geometric-memory}
\end{equation}
where $M$ is the final \emph{geometric memory} (a set of tokens, not a point
cloud) and $F^{(l)}$ are intermediate stage features. No future image enters
the encoder.

\subsection{Two Geometric Read-outs}
\label{sec:geometry-heads}

\paragraph{Dense head.}
A DPT-style decoder $\mathcal D$~\citep{ranftl2021dpt} reads four intermediate
stages and predicts, for every view, a depth map and a point map in that
camera's frame:
\begin{equation}
 \big(\widehat D_{t,c},\,\widehat P_{t,c}\big)
 =\mathcal D\big(\{F^{(l)}_{t,c}\}_{l\in\{3,6,9,12\}}\big).
 \label{eq:dense-outputs}
\end{equation}
Supervision combines two sources. Projected LiDAR is measured and metric but
covers about $10\%$ of pixels. MoGe-2~\citep{wang2025moge2} gives a dense
prediction everywhere; we re-anchor it offline to each training image's LiDAR
with one scale and shift, so both sources share LiDAR's scale and no test data
is used. The dense loss is
\begin{equation}
 \mathcal L_{\mathrm{dense}}=
 \mathcal L_{\mathrm{teacher}}+\beta_{\mathrm{lidar}}\mathcal L_{\mathrm{lidar}}
 +\beta_{\mathrm{grad}}\mathcal L_{\nabla\log d}
 +\beta_{\mathrm{normal}}\mathcal L_{\mathrm{normal}},
 \label{eq:dense-loss}
\end{equation}
i.e.\ teacher fitting, LiDAR fitting, and two structural terms (log-depth
gradients and surface normals). Only the teacher term is down-weighted by
distance and by a learned uncertainty.

\paragraph{Point query head.}
Following D4RT~\citep{zhang2026d4rt}, a query asks: \emph{where is the surface
seen by camera $c$ at pixel $(u,v)$ and time $\tau_s$, at time $\tau_q$?} We
write $q=(c,u,v,\tau_s,\tau_q)$; the query is also given the pixel's Pl\"ucker
ray and a small RGB patch. An 8-layer decoder $\mathcal Q$ cross-attends from
the query to $M$ and predicts a metric position and a displacement in
\texttt{ego\_0}:
\begin{equation}
 \big(\widehat x_q,\ \widehat{\Delta x}_q\big)=\mathcal Q(q;\,M).
 \label{eq:query-outputs}
\end{equation}
Queries never attend to each other, so each answer is independent of which
other queries are asked. $\tau_q=\tau_s$ asks for current geometry and another
observed $\tau_q$ asks for tracking; training with $\tau_q>0$ gives the future
variant of Appendix~\ref{app:future}.

\paragraph{Query targets.}
Queries are anchored on real LiDAR points $x^*_s$. A point on a moving object
is carried along by its annotated box $B(\tau)$; a static point stays put:
\begin{equation}
 x^*_q=B(\tau_q)\,B(\tau_s)^{-1}\,x^*_s,\qquad
 \Delta x^*_q=x^*_q-x^*_s .
 \label{eq:query-targets}
\end{equation}
Box-rigid motion is an approximation for pedestrians and cyclists. Boxes and
track identities build targets only and never enter the model. The query loss
fits position and displacement and asks the two to agree:
\begin{equation}
 \mathcal L_{\mathrm{query}}=
 \ell\big(\widehat x_q,x^*_q\big)
 +\lambda_\Delta\,\ell\big(\widehat{\Delta x}_q,\Delta x^*_q\big)
 +\lambda_c\,\rho\big(\widehat x_s+\widehat{\Delta x}_q-\widehat x_q\big),
 \label{eq:query-loss}
\end{equation}
where $\rho$ is smooth-L1, $\ell$ is $\rho$ with learned uncertainty
weighting~\citep{kendall2017uncertainty}, and $\widehat x_s$ is the answer to the
same pixel queried at $\tau_s$.

\paragraph{Joint objective.}
Both heads train the same encoder:
\begin{equation}
 \mathcal L_{\mathrm{geom}}=\mathcal L_{\mathrm{query}}
 +\lambda_d\mathcal L_{\mathrm{dense}}
 +\lambda_{qd}\mathcal L_{\mathrm{query\text{-}dense}}
 +\lambda_{rp}\mathcal L_{\mathrm{reproj}}.
 \label{eq:joint-geometry-loss}
\end{equation}
The two small coupling terms make the query answer agree with the dense point
map at the same pixel, and make a predicted point reproject onto its pixel in
another observed view (Appendix~\ref{sec:variants}). Removing the dense head
(D0) removes $\mathcal L_{\mathrm{dense}}$ and $\mathcal L_{\mathrm{query\text{-}dense}}$;
removing the query head (D1) removes the query terms.

\subsection{Planning on the Frozen Memory}
\label{sec:planner}

For planning the encoder is frozen and neither geometric head is run. A
scene-token adapter $\mathcal A$ gives each camera $16$ learnable queries that
cross-attend to that camera's tokens in $M$, yielding $128$ scene tokens $S$.
The DrivoR planner~\citep{kirby2026drivor} proposes $K$ trajectories from $S$
and the ego state $e$, scores them, and returns the best:
\begin{equation}
 S=\mathcal A(M)\in\mathbb R^{128\times256},\qquad
 \widehat{\mathcal T}=\arg\max_{\mathcal T_k\in\mathcal P(S,e)}
 \mathcal S\big(S,e,\mathcal T_k\big).
 \label{eq:planning}
\end{equation}
Only $\mathcal A$, $\mathcal P$ and $\mathcal S$ are trained, with the
backend's own imitation and scoring losses and one recipe for every encoder.

\section{Experiments}

\subsection{Setup}
\label{sec:setup}

\paragraph{Training.}
N1 (dense $+$ query), D0 (query only) and D1 (dense only) continue from one
dual-head warm-up checkpoint, trained from DINOv3 on about a fifth of the
NAVSIM training corpus. Each arm then trains $12000$ further steps at global
batch $64$ on the same frozen list of $17004$ scenes; the arms differ only in
which heads remain. For planning every encoder is frozen, and the adapter and
planner are trained with one recipe ($20$ epochs, global batch $256$,
final-epoch weights). Configurations are in Appendix~\ref{sec:variants}.

\paragraph{Evaluation.}
All quantitative main-text results are scored on the NAVSIM/OpenScene
\texttt{test} split ($136$ logs).
\emph{Geometry} uses all $1961$ non-overlapping scenes, camera
\texttt{CAM\_F0}, projected-LiDAR ground truth, $Z$-depth in $[1,80]$\,m and
scene-macro means. No dynamic-object mask is applied, so we call this
\emph{current-frame} geometry. Query-head motion metrics use the same $1961$
scenes. \emph{Planning} uses all $12146$ official \texttt{navtest} tokens with
zero failures. Paired comparisons use a bootstrap over the $136$ logs ($20000$
resamples). All arms use one training seed, so intervals reflect evaluation
variability only; further protocol details are in
Appendix~\ref{sec:hygiene}.

\subsection{NAVSIM v1 planning benchmark}
\label{sec:planning-benchmark}

\begin{table}[t]
\centering
\caption{\textbf{Planning on NAVSIM v1 NAVTEST, non-reactive evaluation.}
$0$--$100$ scale, higher is better; C and L denote camera and LiDAR inputs at
inference. Literature rows are transcribed from Table~6 of
LiAuto-GeoX~\citep{lian2026geox} (arXiv:2606.05774v2), with citations to the
original papers; they are not our reproductions. GeoAct uses the frozen N1
encoder with a trainable scene-token adapter and DrivoR-based planner, on all
$12146$ official \texttt{navtest} tokens with zero failures. NC: no-at-fault
collision; DAC: drivable-area compliance; TTC: time-to-collision; Comf.:
comfort; EP: ego progress. \textbf{Bold}: best per column; comfort saturates
and is not bolded.}
\label{tab:navsim-pdms-main}
\small
\setlength{\tabcolsep}{4pt}
\begin{tabular*}{\linewidth}{@{\extracolsep{\fill}}p{0.36\linewidth}lcccccc@{}}
\toprule
Method & Input & NC$\uparrow$ & DAC$\uparrow$ & TTC$\uparrow$ & Comf.$\uparrow$ & EP$\uparrow$ & PDMS$\uparrow$ \\
\midrule
\multicolumn{8}{l}{\textit{Traditional end-to-end methods}} \\
UniAD~\citep{hu2023uniad} & C & 97.8 & 91.9 & 92.9 & 100 & 78.8 & 83.4 \\
TransFuser~\citep{prakash2021transfuser} & C\&L & 97.7 & 92.8 & 92.8 & 100 & 79.2 & 84.0 \\
Hydra-MDP~\citep{li2024hydramdp} & C\&L & 98.3 & 96.0 & 94.6 & 100 & 78.7 & 86.5 \\
GoalFlow~\citep{xing2025goalflow} & C\&L & 98.3 & 93.8 & 94.3 & 100 & 79.8 & 85.7 \\
ARTEMIS~\citep{feng2025artemis} & C\&L & 98.3 & 95.1 & 94.3 & 100 & 81.4 & 87.0 \\
DiffusionDrive~\citep{liao2025diffusiondrive} & C\&L & 98.2 & 96.2 & 94.7 & 100 & 82.2 & 88.1 \\
VADv2~\citep{chen2026vadv2} & C & 98.3 & 97.4 & 95.7 & 100 & 82.3 & 89.3 \\
DriveSuprim~\citep{yao2026drivesuprim} & C\&L & 97.8 & 97.3 & 93.6 & 100 & 86.7 & 89.9 \\
\midrule
\multicolumn{8}{l}{\textit{Vision-language-action methods}} \\
AdaThinkDrive~\citep{luo2025adathinkdrive} & C & 98.5 & 94.4 & 94.9 & 100 & 79.9 & 86.2 \\
AutoVLA~\citep{zhou2025autovla} & C & 98.4 & 95.6 & \textbf{98.0} & 99.9 & 85.9 & 89.1 \\
ReCogDrive~\citep{li2026recogdrive} & C & 98.2 & 97.8 & 95.2 & 99.8 & 83.5 & 89.6 \\
DriveVLA-W0~\citep{li2026drivevlaw0} & C & 98.7 & \textbf{99.1} & 95.3 & 99.3 & 83.3 & 90.2 \\
\midrule
\multicolumn{8}{l}{\textit{World-model methods}} \\
DrivingGPT~\citep{chen2025drivinggpt} & C & 98.9 & 90.7 & 94.9 & 95.6 & 79.7 & 82.4 \\
LAW~\citep{li2025law} & C & 96.4 & 95.4 & 88.7 & 99.9 & 81.7 & 84.6 \\
Epona~\citep{zhang2025epona} & C & 97.9 & 95.1 & 93.8 & 99.9 & 80.4 & 86.2 \\
WoTE~\citep{li2025wote} & C\&L & 98.5 & 96.8 & 94.9 & 99.9 & 81.9 & 88.3 \\
PWM~\citep{zhao2025pwm} & C & 98.6 & 95.9 & 95.4 & 100 & 81.8 & 88.1 \\
DriveLaW~\citep{xia2026drivelaw} & C & \textbf{99.0} & 97.1 & 96.7 & 100 & 81.3 & 89.1 \\
\midrule
\multicolumn{8}{l}{\textit{Geometric-reconstruction methods}} \\
DVGT-2~\citep{zuo2026dvgt2} & C & 97.8 & 97.2 & 93.9 & 100 & 83.4 & 88.6 \\
DVGT-2-NAVSIM~\citep{zuo2026dvgt2} & C & 98.7 & 97.9 & 95.8 & 100 & 84.3 & 90.3 \\
LiAuto-GeoX~\citep{lian2026geox} & C & 98.6 & 97.5 & 95.2 & 100 & 85.8 & 90.6 \\
\midrule
\multicolumn{8}{l}{\textit{Our method}} \\
GeoAct (ours) & C & 98.95 & 98.10 & 95.92 & 99.99 & \textbf{87.36} & \textbf{91.78} \\
\bottomrule
\end{tabular*}
\end{table}

GeoAct reaches PDMS $91.78$, above the strongest listed row (LiAuto-GeoX,
$90.6$), with most of the margin in ego progress. These are third-party numbers
with different inputs, data and planners, so we treat them as context; our
conclusions rest on the same-planner comparison of Table~\ref{tab:pdms}.

\subsection{Metric geometry on the NAVSIM/OpenScene \texttt{test} split}
\label{sec:geometry}

\begin{table}[t]
\centering
\caption{\textbf{Depth and point-cloud reconstruction, NAVSIM/OpenScene
\texttt{test}.} Protocol: $1961$ scenes / $136$ logs, CAM\_F0, projected LiDAR,
$Z$-depth $[1,80]$\,m, scene-macro means. $N$ is the number of scored scenes.
RMSE, Acc, Comp and Chamfer (CD${}={}$Acc${}+{}$Comp) are in meters. ``None''
means no test-GT alignment; LOO and oracle scaling consume test GT and are
diagnostics, not deployment results. All rows are our evaluations, not
original-paper scores, and inputs differ across models.}
\label{tab:geometry}
\small
\setlength{\tabcolsep}{3pt}
\begin{tabular*}{\linewidth}{@{\extracolsep{\fill}}llrccccccc@{}}
\toprule
Method & Scale & $N$ & \multicolumn{3}{c}{Depth} & \multicolumn{4}{c}{Point cloud} \\
\cmidrule(lr){4-6}\cmidrule(lr){7-10}
 & & & AbsRel$\downarrow$ & $\delta_{1.25}\uparrow$ & RMSE$\downarrow$ & Acc$\downarrow$ & Comp$\downarrow$ & CD$\downarrow$ & AUC-F$\uparrow$ \\
\midrule
\multicolumn{10}{l}{\textit{External reference models (evaluated locally)}} \\
VGGT-Omega & none & 1961 & 0.9496 & 0.0000 & 25.866 & --- & --- & --- & --- \\
VGGT-Omega & oracle & 1961 & \textbf{0.1010} & \textbf{0.8945} & 7.115 & --- & --- & --- & --- \\
GeoX & none & 1961 & 0.9572 & 0.0000 & --- & --- & --- & --- & --- \\
GeoX & LOO & 1961 & 0.2808 & 0.5335 & 10.491 & 1.5371 & 1.2736 & 2.8107 & 0.4361 \\
GeoX & oracle & 1961 & 0.1462 & 0.8595 & 8.589 & 1.0019 & 0.7268 & 1.7287 & 0.6756 \\
DVGT-2 & none & 1953 & 0.3536 & 0.4322 & 10.489 & 1.7802 & 1.5201 & 3.3003 & --- \\
DVGT-2 & LOO & 1953 & 0.1779 & 0.7793 & 7.472 & 0.9209 & 1.1768 & 2.0977 & 0.6058 \\
DVGT-2 & oracle & 1953 & 0.1383 & 0.8435 & 6.975 & 0.7798 & 0.7835 & 1.5633 & 0.6820 \\
\midrule
\multicolumn{10}{l}{\textit{GeoAct dense read-out: main model and matched continuations}} \\
GeoAct N1 & none & 1961 & 0.1093 & 0.8836 & 6.249 & 0.6859 & 0.5713 & \textbf{1.2573} & \textbf{0.7163} \\
GeoAct D1 & none & 1961 & 0.1091 & 0.8835 & 6.283 & 0.6924 & \textbf{0.5693} & 1.2617 & 0.7158 \\
GeoAct S0 & none & 1961 & 0.1091 & 0.8838 & \textbf{6.243} & \textbf{0.6840} & 0.5741 & 1.2581 & 0.7157 \\
\bottomrule
\end{tabular*}
\par\smallskip
\begin{minipage}{\linewidth}
\footnotesize
References: VGGT-Omega~\citep{wang2026vggtomega}, GeoX~\citep{lian2026geox},
DVGT-2~\citep{zuo2026dvgt2}. GeoAct and GeoX receive calibration; DVGT-2
estimates poses; VGGT-Omega-1B-512 receives RGB only, on our $4\times8$-view
$288\times512$ input. D1 drops the query branch; S0 drops the structural losses
(Appendix~\ref{app:struct}). Bold is best per column over all rows, so bold
oracle values need test GT. DVGT-2 fails on $8$ scenes; ``---'' is unavailable.
Point clouds are unprojected from each model's depth.
\end{minipage}
\end{table}

\paragraph{Metric depth without test-time alignment.}
Without any test-time fit, GeoAct ($0.1093$ AbsRel, $1.257$\,m CD) is more
accurate than GeoX even after GeoX receives a per-scene oracle scale ($0.1462$,
$1.729$\,m), and than DVGT-2 under leave-one-out scaling ($0.1779$); DVGT-2 also
fails on $8/1961$ scenes by emitting negative depth. VGGT-Omega, an RGB-only model about ten times
larger, is not metric raw ($0.9496$) but reaches the best AbsRel ($0.1010$) once
given an oracle scale; GeoAct keeps the best RMSE and point-cloud metrics,
unaligned. Our claim is therefore competitive geometry \emph{in metres without
any test-time fit}, not the best shape. The query read-out of the same
checkpoints reaches $0.1125$ (N1) and $0.1156$ (D0) on a different depth
support, so it is only compared within the query head.

\paragraph{Lower AbsRel does not imply sharper edges.}
We split LiDAR-supported pixels into \emph{edge} (local depth ratio $>1.25$)
and \emph{smooth} ($\le1.05$) cells (Appendix~\ref{app:sharp}). Unscaled
GeoAct has the lowest AbsRel on both, even against oracle-scaled references: smooth $0.0795$ versus $0.1100$ (GeoX) and $0.1096$
(DVGT-2), edge $0.2518$ versus $0.2991$ and $0.2772$. Yet all three models
\emph{attenuate} depth discontinuities alike: contrast fidelity, the median
ratio of predicted to true log-depth contrast on edge cells ($1.0$ is exact),
is $0.099$, $0.094$ and $0.105$. Predicted jumps are about a tenth of their true
magnitude, whichever model has the lowest depth error.

\subsection{The dense/sparse supervision trade-off}
\label{sec:tradeoff}

\begin{table}[!htbp]
\caption{Controlled continuation from one shared checkpoint, all on the
$1961$ \texttt{test} scenes. Left block: query-head point metrics. Right
column: query-head AbsRel.
$I_{\mathrm{zero}}=1-\overline{\mathrm{EPE}}_{\mathrm{model}}/\overline{\mathrm{EPE}}_{\mathrm{zero}}$
(means over all moving queries), where the zero-motion baseline keeps the
\emph{ground-truth} source position; it is a diagnostic, not a deployable
comparison.}
\label{tab:tradeoff}
\begin{center}
\small
\begin{tabular}{lcccc}
\toprule
 & CurrentXYZ EPE (m)$\downarrow$ & moving EPE (m)$\downarrow$ & $I_{\mathrm{zero}}\uparrow$ & Test AbsRel$\downarrow$ \\
\midrule
N1 (dense $+$ query) & \textbf{3.208} & 5.565 & 0.025 & \textbf{0.1125} \\
D0 (query only)      & 3.276 & \textbf{5.236} & \textbf{0.082} & 0.1156 \\
\bottomrule
\end{tabular}
\end{center}
\end{table}

\begin{figure}[t]
    \centering
    \includegraphics[width=\linewidth]{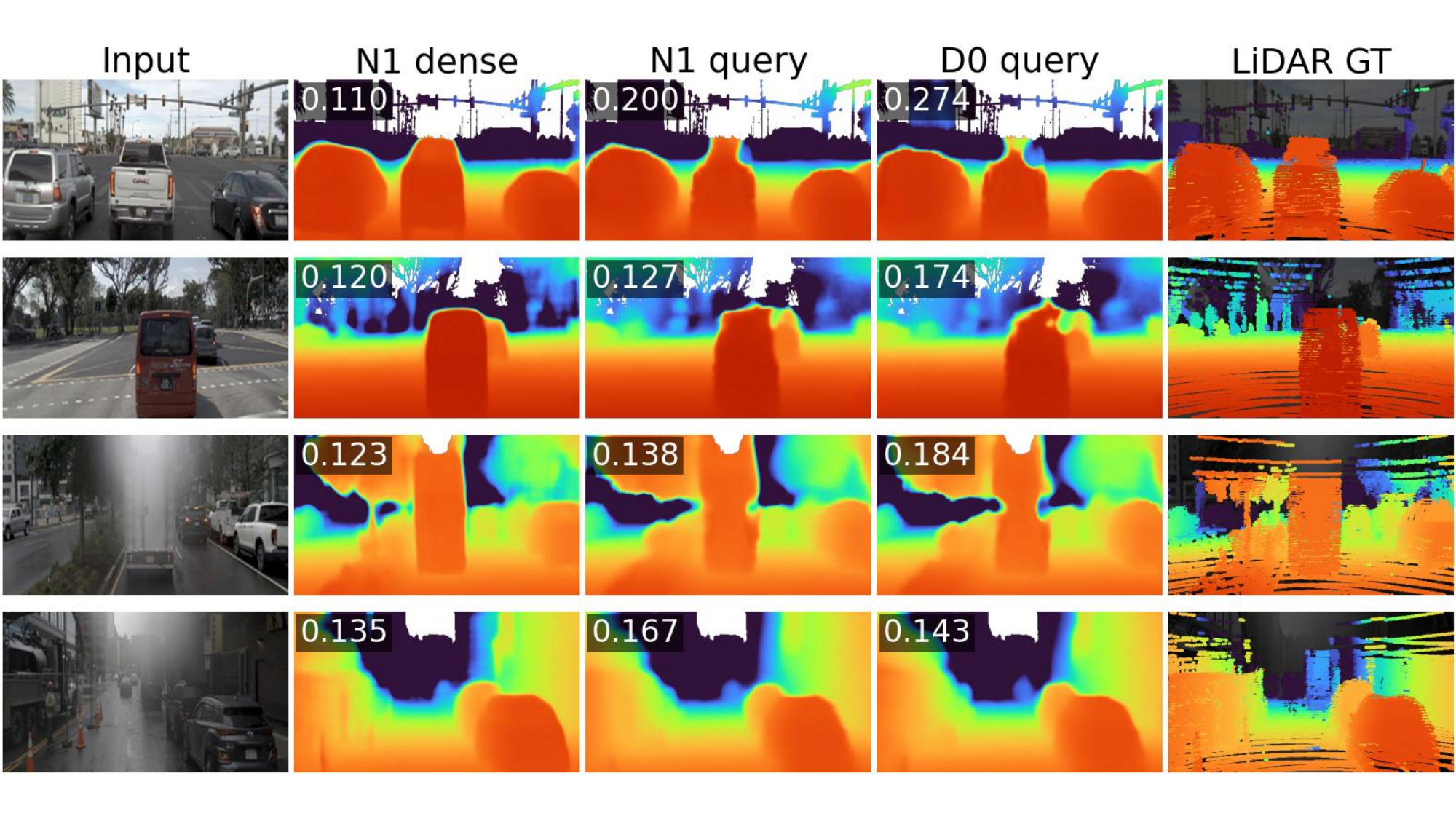}
    \caption{\textbf{Dense and query read-outs on \texttt{test} scenes (CAM\_F0).}
    Columns: input, the N1 dense (DPT) head, the query heads of N1 and D0, and
    projected LiDAR on the same colour scale. Query heads are read by querying
    every fourth pixel at the current time and converting the answer to camera
    $Z$-depth. Pixels outside MoGe-2's native-validity mask (mostly sky) are
    blanked for every model alike. Inset numbers are per-scene AbsRel against
    projected LiDAR. The dense head gives the sharpest object boundaries and the
    lowest error in all four scenes ($0.110$--$0.135$). Part of the sharpness
    gap comes from the $4$-pixel query grid, so it is not a pure property of the
    read-out. Scenes are selected; aggregate numbers are in
    Tables~\ref{tab:geometry} and~\ref{tab:tradeoff}.}
    \label{fig:query-depth}
\end{figure}

\begin{figure}[t]
    \centering
    \includegraphics[width=\linewidth]{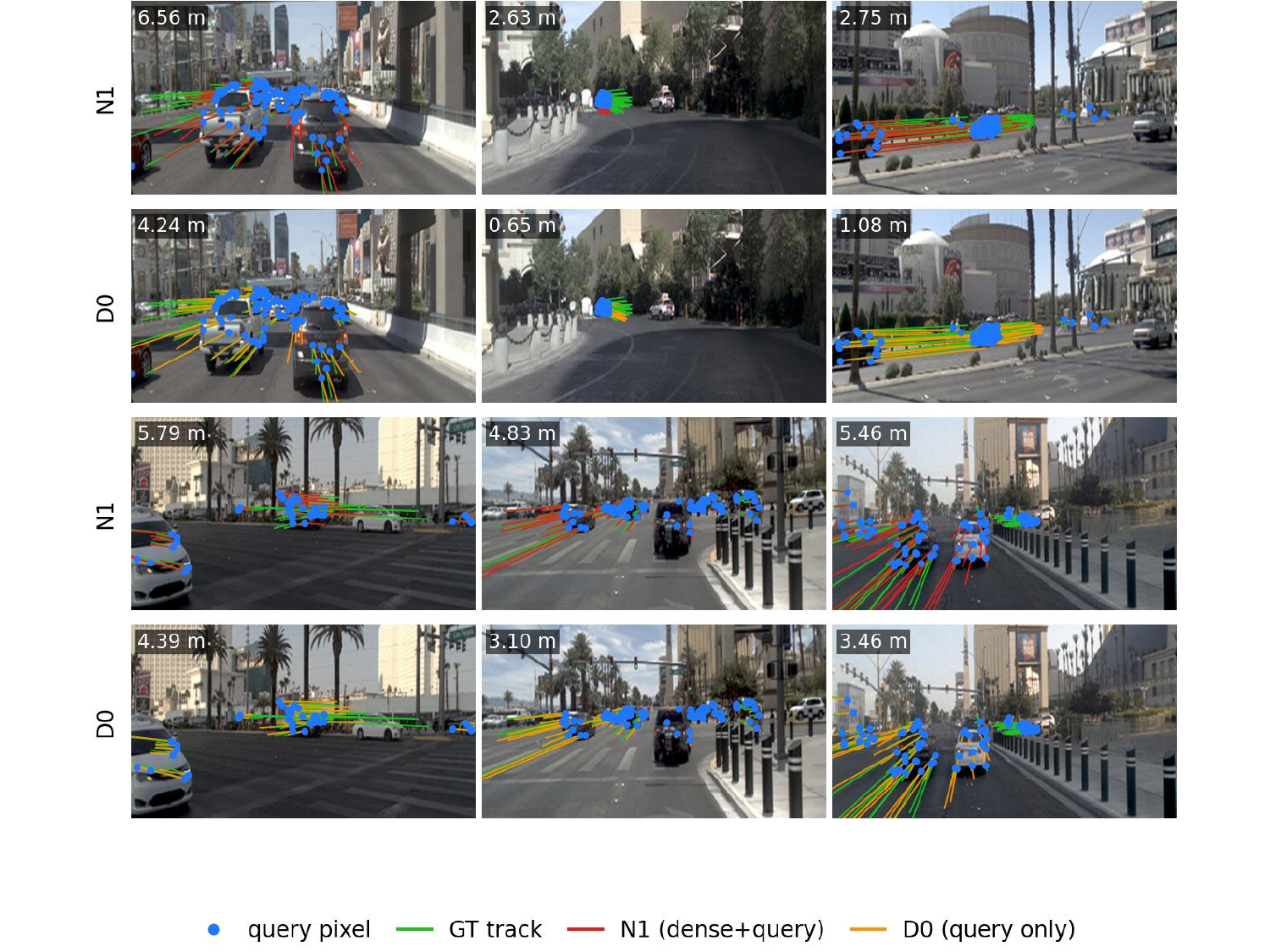}
    \caption{\textbf{Observed-motion tracking of moving points.} Six scenes in
    two blocks of three columns; in each block the upper row is N1 and the lower
    row D0, on the same queries. Each query pixel (blue) asks where its surface
    point was in an earlier observed frame; green is the ground-truth track,
    obtained by transporting the LiDAR point with its annotated box
    (Eq.~\ref{eq:query-targets}); red and orange are the N1 and D0 predictions,
    with median 3D EPE inset. Scenes come from training-pool logs excluded from
    training by a log-level split, and are six of the twelve with the largest
    N1--D0 gap among $97$ such scenes; aggregates on \texttt{test} are in
    Table~\ref{tab:tradeoff}.}
    \label{fig:tracking}
\end{figure}

N1 and D0 differ only in the dense-branch switch, and both are scored on the
same $402$k current and $367$k moving-point queries. Removing the dense branch
\emph{improves} motion: moving-point EPE falls from $5.565$ to $5.236$\,m
($-5.9\%$) and $I_{\mathrm{zero}}$ rises from $0.025$ to $0.082$ (Figure~\ref{fig:tracking}); the gain
grows with displacement, from $-5.1\%$ at $1$--$3$\,m to $-6.8\%$ above
$10$\,m. The same removal \emph{degrades} current-frame geometry:
CurrentXYZ EPE rises from $3.208$ to $3.276$\,m and query-head AbsRel from
$0.1125$ to $0.1156$ (paired CI $[+0.0025,+0.0036]$; Figure~\ref{fig:query-depth}).
This ablates a supervision \emph{package} --- dense regression and the
query--dense coupling --- and D0 inherits dense-supervised history from the
warm-up checkpoint, so any mechanism remains a hypothesis. The mirror ablation
D1 leaves dense geometry essentially unchanged ($0.10910$ versus $0.10933$ for
N1, a $0.21\%$ relative effect). We keep N1 as the main model because it is the
only arm that is strong on both axes at once: it matches D1 on dense geometry,
beats D0 on query-head geometry, and is statistically indistinguishable from the
best arm on PDMS (Section~\ref{sec:planning}). It is a balanced choice across
geometry and planning, not the per-metric winner on either.

\subsection{Representation comparisons under a shared planner}
\label{sec:planning}

All rows in Table~\ref{tab:pdms} use the same planner architecture and recipe on
a frozen encoder; the encoder and its input budget differ.

\begin{table}[t]
\centering
\caption{\textbf{Representation comparisons and supervision ablations under a
shared planner.} All rows use the same $12146$ official \texttt{navtest}
metric-cache tokens with zero failures, on the $0$--$100$ scale of
Table~\ref{tab:navsim-pdms-main}, and share planner architecture, loss recipe,
training split and checkpoint-selection rule. \textbf{Bold marks the best value
per column}; comfort is identical to two decimals and is not bolded. N1 is our
main model but does not attain the best PDMS --- D0 does, by $0.09$ points.
\emph{None of the differences within block B survives our multiple-comparison
correction}; the N1- and D0-versus-GeoX PDMS gaps do.}
\label{tab:pdms}
\small
\setlength{\tabcolsep}{3pt}
\begin{tabular*}{\linewidth}{@{\extracolsep{\fill}}lccccccc@{}}
\toprule
Encoder / supervision & NC$\uparrow$ & DAC$\uparrow$ & EP$\uparrow$ & TTC$\uparrow$ & Comf.$\uparrow$ & DDC$\uparrow$ & \textbf{PDMS}$\uparrow$ \\
\midrule
\multicolumn{8}{l}{\textit{A. Reference encoder}} \\
GeoX & 98.76 & 97.93 & 85.41 & \textbf{95.92} & 99.99 & 96.95 & 90.83 \\
\midrule
\multicolumn{8}{l}{\textit{B. GeoAct supervision ablations}} \\
Dense only (D1) & 98.81 & 98.02 & 86.87 & 95.51 & 99.99 & 96.95 & 91.32 \\
Query only (D0) & 98.76 & \textbf{98.29} & \textbf{87.53} & 95.69 & 99.99 & 96.91 & \textbf{91.87} \\
Dense + Query (N1) & \textbf{98.95} & 98.10 & 87.36 & \textbf{95.92} & 99.99 & \textbf{97.01} & 91.78 \\
\bottomrule
\end{tabular*}
\par\smallskip
\begin{minipage}{\linewidth}
\footnotesize
All rows use the planner of Section~\ref{sec:planner} with independently trained
weights. GeoX uses $4$ cameras $\times$ $1$ frame and $64$ scene registers,
whereas GeoAct uses $8\times4$ frames and $128$ registers: the readout design is
shared, the input budgets are not. In block B, Dense and Query name the
supervision branch, and all three variants share a dual-head initialisation.
DDC is driving-direction compliance and has zero weight in the v1 scorer.
For reference, the original DrivoR reports $93.1$ PDMS with its visual encoder
trained end-to-end for $25$ epochs; every row here keeps the encoder frozen and
trains the planner for $20$ epochs, so the two numbers are not comparable.
\end{minipage}
\end{table}

\paragraph{GeoAct versus GeoX.}
Both GeoAct memories beat the frozen GeoX memory under the same planner budget ($+0.95$ and
$+1.04$ PDMS; log-clustered paired intervals $[+0.35,+1.59]$ and
$[+0.40,+1.74]$ after Bonferroni correction over seven metrics), with the
largest increase in ego progress. GeoX is also geometrically pre-trained but reads $4$ cameras
$\times$ $1$ frame with $64$ registers, so the gap measures representation and
input budget jointly. N1 gains EP without losing NC or TTC. Within block B the
mean EP order is D0 $>$ N1 $>$ D1, but none of these differences is significant.
The GeoX arm is trained with the same budget and final-epoch rule as ours
(Appendix~\ref{app:geoxbudget}).

\paragraph{Better geometry does not give a higher PDMS here.}
N1 is reliably better than D0 on current-frame geometry, yet scores $91.78$
versus $91.87$ ($\Delta=-0.091$, 95\% CI $[-0.453,+0.253]$). D1 reaches $91.32$,
and no difference within block B survives correction. This is a failure to
detect a difference, not a proof of equivalence, and N1 and D0 differ in two
abilities in opposite directions rather than in geometry alone. The two
advantages may offset inside the planner, the planner may be insensitive to
geometry at this accuracy, or the $128$-token adapter may bottleneck both;
separating these needs an arm that improves geometry without hurting motion and
an adapter-capacity control.

\section{Discussion and Limitations}

\paragraph{Information budget and labels.} GeoAct consumes intrinsics,
extrinsics and history ego poses. This is realistic for a vehicle and is why we
report metric numbers without test-time alignment, but it makes every comparison
with unposed models a \emph{protocol} comparison; we never rank a GeoAct metric
row against an oracle-scaled row without saying so. Dynamic query targets come
from rigid transport of LiDAR points by annotated boxes: vehicles are well
served, pedestrians and cyclists are approximations, and none of it is dense
non-rigid 4D ground truth.

\paragraph{Statistics and scope.} All results use one training seed, so
bootstrap intervals capture evaluation variability only. The shared \texttt{test}
data were inspected repeatedly during development, which makes borderline
intervals weaker than nominal. Section~\ref{sec:planning} shows no detectable
PDMS difference between two memories differing measurably in current-frame
geometry, under one transfer protocol, planner, seed and non-reactive benchmark;
it does not license the general claim that geometric accuracy is irrelevant for
driving.

\paragraph{Missing controls.} The comparison with GeoX is not input-matched,
all planning results keep the encoder frozen, and we have no adapter-capacity
study, so we cannot say whether a jointly trained planner or a wider adapter
would expose geometry differences that the current interface hides. The
future-prediction variant (Appendix~\ref{app:future}) lacks an
information-matched constant-velocity baseline.

\section{Conclusion}

We built one calibration-aware spatio-temporal memory answering both dense and
sparse metric geometry queries, measured how the two supervisions trade off
under a controlled continuation, and tested how far the resulting geometry
travels into a planner behind a frozen interface. The geometry is strong under
its protocol, the trade-off is measured on the official test split,
and the transfer result is mixed in an instructive way: frozen GeoAct memories
score above a frozen GeoX memory under the same planner budget, though that
reference still differs in input budget, while between our own matched arms --- which differ in
current-frame geometry and in motion prediction, in opposite directions --- no
planning difference is detectable. We also find that lower depth error does not
buy higher edge-contrast fidelity, which suggests the field's default metric
leaves a relevant axis unexamined. Input-matched baselines, adapter-capacity
controls and repeated seeds are needed to turn these observations into causal
attributions.

\subsection*{AI use statement}
Generative AI tools were used in three ways. First, for code assistance during
implementation of training, evaluation and analysis scripts; all such code was
reviewed, executed and tested by the authors, and no result in this paper comes
from code that was not run. Second, for literature-search assistance and for
editing the manuscript's English; the authors are responsible for all claims and
citations, and checked each reference against its source or, where a field could
not be confirmed, flagged it internally rather than asserting it. Third, for
drafting and revising prose in this manuscript under author direction.
Generative AI was not used to
generate, impute or adjust any experimental number. Every reported value was
produced by a logged experiment run and independently re-read from the
experiment ledger and its stored metric artifacts.

\subsection*{Ethics statement}
This work uses publicly available driving datasets under their respective
licences and involves no human subjects, no personally identifying annotation
and no new data collection. The driving scenes contain recordings of public
roads made by the dataset providers, who are responsible for the privacy
processing applied to them. Our planning evaluation is non-reactive: the
simulated environment does not respond to the ego trajectory, so the reported
PDMS values measure agreement with a scoring function on logged scenarios and
are \emph{not} a safety certification. Nothing in this paper should be read as
evidence that the described system is safe to deploy. The geometric read-outs
are trained on and evaluated against sparse LiDAR and pseudo-labels, both of
which carry the biases of the environments in which the data were collected.

\subsection*{Reproducibility statement}
Section~\ref{sec:method} specifies the architecture and objectives, and
Appendix~\ref{sec:variants} gives the exact configuration of every reported
variant, including loss weights, query mixture, optimiser settings and the
shared initialisation checkpoint from which the three supervision continuations
branch. Appendix~\ref{app:blocks} states the standard block definitions omitted
from the main text. Evaluation protocols --- scene lists, depth support,
scale-alignment conventions, bootstrap procedure and failure accounting --- are
in Section~\ref{sec:setup} and
Appendices~\ref{app:struct}--\ref{sec:hygiene}. Every evaluation uses a frozen
token list. Results in this paper use a single training seed; we note where that
limits the strength of a comparison.

\clearpage
\appendix
\section{Appendix}

\subsection{Model Variants and Implementation Details}
\label{sec:variants}

We collect experiment-specific configurations here rather than making variants
part of the Methodology. The three NAVSIM supervision continuations share the
encoder architecture, corpus and schedule, and start from one common
dual-head warm-up checkpoint trained from DINOv3 on a small NAVSIM subset. The mixed-corpus and
future-prediction configurations are separate recipes, not single-factor
ablations of the NAVSIM main model.

\begin{table}[!htbp]
\caption{Main model variants (S0 differs from N1 only in the structural loss
weights; Appendix~\ref{app:struct}).
The three NAVSIM continuations start from the same shared initialisation
checkpoint, reset optimizer and scheduler, and use the same frozen 17004-scene
NAVSIM token list, $12000$ additional steps and global batch $64$.}
\label{tab:variants}
\begin{center}
\small
\begin{tabular}{llllll}
\toprule
ID & read-outs & init & steps & corpus & queries/scene \\
\midrule
\textbf{N1} & dense $+$ query, $+$structural & shared init & $12000$ & NAVSIM 17004 & 512 \\
D0 & query only & shared init & $12000$ & NAVSIM 17004 & 512 \\
D1 & dense only & shared init & $12000$ & NAVSIM 17004 & --- \\
W0 & query only & scratch & 40000 & 0.32 Waymo / 0.68 NAVSIM & 1024 \\
F1 & query only, causal, $t_{\mathrm{tgt}}>0$ & W0 & 60000 & 0.32 / 0.68 & 1024 \\
\bottomrule
\end{tabular}
\end{center}
\end{table}

D0 removes the $70$ dense-head tensors, dense losses and query--dense coupling.
D1 removes the $134$ query-head tensors and the associated query losses.
Retained weights are loaded unchanged from the shared checkpoint at
initialization; the encoder is subsequently optimized under each arm's
supervision. The comparison therefore concerns continuation objectives, not
models with no prior exposure to the removed supervision.

\paragraph{Geometry optimization and targets.}
The NAVSIM dual-head continuation freezes DINOv3 for the first $1000$
optimization steps, then optimizes it at learning rate $10^{-5}$; it is not
frozen throughout geometry training. The requested current/static/moving
query mixture is $0.4/0.2/0.4$. A track is classified as moving when its
displacement across the observed window exceeds $1$\,m. Returns within
$0.30$\,m of a moving box's floor are excluded from rigid transport, not
removed from the static query pool.

In Eqs.~\eqref{eq:query-loss}--\eqref{eq:joint-geometry-loss}, the main
configuration uses $\lambda_\Delta=0.5$, $\lambda_c=0.1$, $\lambda_d=4.0$,
$\lambda_{qd}=0.1$ and $\lambda_{rp}=0.05$. Inside the dense objective,
$\beta_{\mathrm{lidar}}=2.0$, $\beta_{\mathrm{grad}}=0.5$ and
$\beta_{\mathrm{normal}}=0.1$; the XYZ regression weight within the teacher
and LiDAR terms is $1.0$. Thus the outer dense weight also multiplies the
LiDAR and structural terms. Dense teacher reliability is
$w(d)=1-(1-0.2)\operatorname{clamp}((d-2)/(80-2),0,1)$ on valid pixels and
zero elsewhere. Query regression does not use this dense-teacher weight.
Structural losses use reliable teacher support, and point-normal comparisons
across depth discontinuities are excluded. Learned log-scales are clipped to
$[-5,5]$; the signed inverse-log XYZ activation is numerically bounded at
$1000$\,m. Optimization uses AdamW~\citep{loshchilov2019adamw}.

\paragraph{Offline teacher alignment.}
The cached teacher depth is produced once, before training. For each image we
take the MoGe-2 prediction $\hat d$ and the projected LiDAR depth $d^{*}$,
keep pixels where both are finite and positive, subsample to at most $25000$
such pixels, and fit a single scale and shift by the robust affine alignment of
MoGe~\citep{wang2024moge,wang2025moge2}, weighted by inverse target depth so
that near-field LiDAR dominates the fit. MoGe-2 is metric in its own right; the
fit re-anchors it to this sensor rig and absorbs residual domain bias, so that
both supervision sources share one scale. The cached label is
$\operatorname{clamp}(\alpha\hat d+\beta,\,0,\,\infty)$, where the clamp removes
the negative depths that a fitted shift can otherwise produce. Images with fewer
than two jointly valid pixels fall back to the projected LiDAR itself. The fit
is per image, uses only training-split data, and is never recomputed at
evaluation time. Because one scale and shift are shared by the whole image, the
procedure transfers LiDAR's metric scale to the teacher but does not correct
local teacher errors, which is one reason the LiDAR term is retained as a
separate, unweighted supervision signal rather than being folded into the
teacher label.

\paragraph{The two coupling terms.}
Eq.~\eqref{eq:joint-geometry-loss} contains two terms that link the heads and
that are only described in words in the main text. Let $q$ be a query with
source camera $c$, source pixel $(u,v)$ and source time $\tau_s$, and let
$\widehat P_{\tau_s,c}$ be the dense point map of that same view. Write
$T_{\tau_s,c}$ for the known camera-to-\texttt{ego\_0} transform. The
query--dense term pulls the two read-outs of the same surface together,
\begin{equation}
 \mathcal L_{\mathrm{query\text{-}dense}}=
 \big\langle m_{qd}\,
 \rho\big(\widehat x_{q,\tau_s}-
 T_{\tau_s,c}\,\operatorname{bilinear}
 (\widehat P_{\tau_s,c};u,v)\big)\big\rangle ,
 \label{eq:query-dense-loss}
\end{equation}
where $\rho$ is smooth-L1 and the transform is applied to the dense prediction
rather than the query prediction, so that both sides are compared in
\texttt{ego\_0}. The mask $m_{qd}$ requires a valid query, an in-bounds source
pixel, and a finite dense prediction at that pixel. This term is \emph{not}
stop-gradient on either side: gradients flow into both heads and hence into the
shared encoder, which is precisely why removing the dense branch in D0 also
removes this coupling and why Section~\ref{sec:tradeoff} describes D0 as an
ablation of a supervision package rather than of one loss.

The reprojection term supervises a predicted point through a second, observed
view. For a query whose target position $\widehat x_q$ is visible in view
$(\tau_q,c')$ with projection $\Pi_{\tau_q,c'}$, and whose ground-truth pixel in
that view is $(u^{*},v^{*})$,
\begin{equation}
 \mathcal L_{\mathrm{reproj}}=
 \big\langle m_{rp}\,
 \rho\big(\Pi_{\tau_q,c'}(\widehat x_q)-(u^{*},v^{*})\big)
 \big\rangle .
 \label{eq:reproj-loss}
\end{equation}
The mask $m_{rp}$ requires the target view to be an \emph{observed} frame, the
projected point to fall in front of that camera and inside its canvas, and the
supporting target pixel to exist; queries failing any condition contribute
nothing rather than a default value. We do not perform explicit occlusion
reasoning, so a point that is geometrically in frustum but occluded in the
target view may still be supervised; this is a known approximation and is the
reason $\lambda_{rp}$ is kept small ($0.05$). Both terms use the same
valid-query, per-group reduction as Eq.~\eqref{eq:query-loss}, and neither is
uncertainty-discounted.

\paragraph{Planning implementation.}
The adapter uses eight attention heads, an FFN expansion ratio of four and
dropout $0.1$. The planner predicts $64$ candidates, each with eight future
$(x,y,\theta)$ poses. The main NAVSIM frozen-transfer recipe uses
$32\times$A100-80G, batch $8$/GPU (global $256$), seed $0$, bf16, gradient clip
$1.0$, AdamW with base learning rate $2\times10^{-4}$ scaled to
$4\times10^{-4}$, $10\%$ warmup plus cosine decay, $20$ epochs and the final
epoch's weights, never a test-selected checkpoint. About $18.0$M of the
$103.9$M parameters are trainable.
The encoder references and GeoAct arms share the planner architecture but
train its weights independently; input-budget differences remain explicit in
Table~\ref{tab:pdms}.

\subsection{Detailed parameterisation}
\label{app:param}

\paragraph{Inputs.}
Let $I_{t,c}$ be the image from camera $c$ at observed time $\tau_t$, with
$\tau_T=0$ at the latest frame. With intrinsics $K_{t,c}$ and
camera-to-\texttt{ego\_0} rotation and origin $(R_{t,c},o_{t,c})$, the ray of
patch-centre pixel $\pi_p$ is
\begin{equation}
 d_{t,c,p}=\frac{R_{t,c}K_{t,c}^{-1}\pi_p}{\|K_{t,c}^{-1}\pi_p\|_2},\qquad
 \ell_{t,c,p}=\big[d_{t,c,p};\ o_{t,c}\times d_{t,c,p}\big].
 \label{eq:plucker}
\end{equation}
DINOv3 class and register tokens are discarded. Position and time use Fourier
features with learned projections, camera identity an embedding table. Padding
masks exclude invalid frames, views and tokens. Each encoder stage uses six
heads and FFN ratio four; temporal slots are image-grid locations, not assumed
point correspondences. $M=\operatorname{Flatten}(\operatorname{LN}(Z^{(12)}))$.

\paragraph{Dense head.}
Each tap $F^{(l)}$ has width $3D=1152$. The DPT decoder projects the taps to four
scales and fuses them coarse-to-fine; a shared convolutional trunk $G$ feeds
$\widehat D=\operatorname{softplus}(g_d(G))$ and
$\widehat P=\chi(g_p(G))$ with
$\chi(r)=\operatorname{sign}(r)(e^{|r|}-1)$, plus a per-pixel log-uncertainty.
$\widehat D$ is camera $Z$-depth and is predicted independently of
$\widehat P$, which is in the OpenCV camera frame. Teacher and LiDAR terms use
independent masks with no reconciliation between them; teacher pixels are
masked by MoGe-2's validity output. Depth residuals are in log space and XYZ
residuals in metres.

\paragraph{Query head.}
The full query is $(c,u,v,\tau_s,\tau_q,\ell_s,\mathbf p_s)$, with
$u=(x+0.5)/W$, $v=(y+0.5)/H$ and $\mathbf p_s$ a bilinearly sampled $9\times9$
RGB patch. Its initial embedding is the sum of separate embeddings of each field
plus a constant task embedding $e_{\mathrm{xyz}}$, which does not encode any
static/dynamic label; the RGB-patch MLP has a zero-initialised output. Each of
the eight layers is pre-normalised cross-attention to $M$ followed by an FFN
(Appendix~\ref{app:blocks}). Position and displacement heads are independent
MLPs, so $\widehat x_q$ is not hard-constrained to $\widehat x_s+\widehat{\Delta x}_q$;
their learned log-scales are clamped and are not calibrated probabilities. In
Eq.~\eqref{eq:query-loss}, $\ell(e,s)=e^{-s}\rho(e)+s$ with $\rho$ smooth-L1,
and every term is averaged separately over current, static and moving query
groups. Near-ground returns are excluded from rigid transport but remain static
targets.

\paragraph{Scene-token adapter.}
For each camera, the $TP$ tokens of $M$ are projected from $D=384$ to $256$ and
read by $16$ camera-specific queries through one residual cross-attention and
one FFN (Eq.~\eqref{eq:scene-adapter}); projection, attention and FFN weights
are shared across cameras.

\subsection{Standard block definitions}
\label{app:blocks}

The encoder, query decoder and scene adapter all use the same pre-normalised
residual pattern, stated here once. For an attention neighborhood $\mathcal A$
with its padding mask,
\begin{equation}
 \begin{aligned}
 \bar Z &= Z+\operatorname{MHA}_{\mathcal A}
   \big(\operatorname{LN}_1(Z),\operatorname{LN}_1(Z),
    \operatorname{LN}_1(Z)\big),\\
 \mathcal B_{\mathcal A}(Z)
   &=\bar Z+\operatorname{FFN}_{\mathcal A}
         \big(\operatorname{LN}_2(\bar Z)\big).
 \end{aligned}
 \label{eq:attention-block}
\end{equation}
Encoder stage $l$ composes three such blocks with independent parameters,
\begin{equation}
 S^{(l)}=\mathcal B^{(l)}_{\mathrm{self}}(Z^{(l-1)}),\quad
 U^{(l)}=\mathcal B^{(l)}_{\mathrm{time}}(S^{(l)}),\quad
 Z^{(l)}=\mathcal B^{(l)}_{\mathrm{view}}(U^{(l)}),
 \label{eq:stv}
\end{equation}
and the dense head reads $F^{(l)}=[S^{(l)}\|U^{(l)}\|Z^{(l)}]$ in Eq.~\eqref{eq:dense-outputs}.
The query decoder replaces self-attention with cross-attention to the shared
memory; during geometric pre-training gradients propagate through $M$ into the
encoder, which is frozen only during planning adaptation. Layer $j$ is
\begin{equation}
 \begin{aligned}
 \bar h_q^{(j)}&=h_q^{(j-1)}+
   \operatorname{MHA}_j\big(\operatorname{LN}_j(h_q^{(j-1)}),M,M\big),\\
 h_q^{(j)}&=\bar h_q^{(j)}+
   \operatorname{FFN}_j\big(\operatorname{LN}'_j(\bar h_q^{(j)})\big),
 \end{aligned}
 \label{eq:query-decoder}
\end{equation}
with no query-to-query attention at any layer. The scene adapter applies the
same pattern once, with the camera-specific registers $R_c$ as queries and a
projected, doubly normalised memory as keys and values,
\begin{equation}
 \begin{aligned}
 \bar M_c&=\operatorname{LN}_m
   \big(\operatorname{LN}_p(M_c)W_p+b_p\big),\\
 H_c&=R_c+\operatorname{MHA}
   \big(\operatorname{LN}_q(R_c),\bar M_c,\bar M_c\big),\\
 Z_c&=\operatorname{LN}_o
   \big(H_c+\operatorname{FFN}(\operatorname{LN}_f(H_c))\big).
 \end{aligned}
 \label{eq:scene-adapter}
\end{equation}

\subsection{Supporting detail for Section~\ref{sec:geometry} and Section~\ref{sec:planning}}

\paragraph{The sharpness diagnostic.}
\label{app:sharp}
For each of the $1961$ scenes we take the projected-LiDAR depth on the canonical
support ($Z$-depth in $[1,80]$\,m, at least $1000$ valid pixels). For every
valid pixel we collect the minimum and maximum valid ground-truth depth over its
$24$-neighbour window at radius $2$; radius $1$ is too small, because sparse
LiDAR rarely has adjacent valid columns. A pixel with at least two valid
neighbours forms a \emph{pair}; pairs whose ground-truth high/low ratio exceeds
$1.25$ are \emph{edge} cells and those at or below $1.05$ are \emph{smooth}
cells, giving medians of about $1857$ and $8135$ cells per scene ($3.76$M and
$16.2$M in total). Contrast fidelity is
$\operatorname{median}\!\big(\log r_{\mathrm{pred}}/\log r_{\mathrm{gt}}\big)$
over a scene's edge cells, where $r$ denotes the high/low ratio in the same
window; scenes with fewer than $20$ usable cells are skipped, and scene medians
are then averaged. Because the quantity is a ratio of log contrasts within one
image, it is invariant to a global scale factor. Sobel log-depth gradient energy
is the mean $|\nabla\log d|$ over the lower two-thirds of the image, excluding
the border, and is likewise scale-invariant. Each reference is given its own
per-case oracle median scale --- the setting most favourable to it, matching the
\emph{oracle} rows of Table~\ref{tab:geometry} --- while GeoAct is evaluated
unscaled.

\paragraph{Other failure modes.} GeoAct and GeoX emit no non-positive depths;
DVGT-2 does so on $1.6\%$ of supported pixels on average. Near-collapse ---
predicting under $5$\,m where ground truth exceeds $15$\,m --- affects
$0.014\%$, $0.021\%$ and $0.26\%$ of pixels respectively.

\paragraph{Structural losses (S0).}
\label{app:struct}
S0 matches N1 in initialisation, corpus, split, schedule and budget; its config
differs from N1's only in \texttt{lambda\_depth\_gradient} and
\texttt{lambda\_normal} ($0.5\to0$ and $0.1\to0$), with the direct dense and
LiDAR weights unchanged. S0 reaches AbsRel $0.109101$ against $0.109330$ for N1, a difference
of $-0.000230$ with paired whole-log 95\% CI $[-0.000350,-0.000107]$. The
interval excludes zero, but the effect is $0.21\%$ relative and the point-cloud
metrics do not move consistently (Table~\ref{tab:geometry}), which is why the
main text reports no consistent benefit rather than a benefit or a harm.

\paragraph{GeoX training budget.}
\label{app:geoxbudget}
The GeoX arm uses the GeoAct planner budget ($20$ epochs, global batch $256$,
final-epoch weights). A shorter schedule ($10$ epochs, global batch $64$,
validation-selected checkpoint) gives $89.99$ PDMS with validation still
rising, so matching the budget matters: it removes about half of the apparent
gap.

\paragraph{Training cost.}
\label{app:cost}
The N1 continuation ran at $3.093$\,s per iteration on $32\times$A100-80G with
global batch $64$ and $18.64$\,GiB peak allocated memory ($20.69$ scenes/s,
including periodic evaluation overhead); the query-only mixed-corpus run reached
$1.969$\,s per iteration and $17.19$\,GiB. These are \emph{training} figures, and
the two runs differ in corpus and query count as well as in read-outs, so the
difference cannot be attributed to the dense head alone.

\paragraph{Inference latency.}
\label{app:latency}
On one A100-SXM4-80GB (bf16, batch $1$, $20$ warm-up and $50$ timed iterations,
median of CUDA-event timings, synthetic GPU-resident inputs, no I/O), the
planning path of N1 --- encoder, adapter and planner, with both geometric heads
disabled --- takes $191.6$\,ms at $3.88$\,GiB peak memory for $4$ frames
$\times$ $8$ cameras; the encoder alone takes $182.0$\,ms. The planning-path
model has $103.9$\,M parameters, of which $86.9$\,M belong to the encoder
(frozen) and the adapter (trained). DVGT-2 on the same $32$-image input takes $841.0$\,ms ($760.6$\,ms
without its point head).

\paragraph{Streaming variant with cached history.}
The architecture supports streaming inference. With causal temporal attention
and time and ray embeddings injected after the spatial--temporal--view stages,
past-frame states can be cached, so each step encodes only the newest frame.
This cuts planning-path latency from $191.9$ to $75.7$\,ms ($2.5\times$), with
cached outputs identical to full causal recomputation. Fine-tuned from N1, the
streaming model stays within a few percent of a matched bidirectional control on
an internal held-out set (dense AbsRel $0.1451$ versus $0.1417$; query EPE
$+4.1\%$ current, $+5.2\%$ moving). It is not the model evaluated in the main
paper.

\subsection{Short-horizon future prediction (exploratory)}
\label{app:future}

A causal variant (F1, Table~\ref{tab:variants}) reuses the same point query with
$t_{\mathrm{tgt}}>0$, under a strict no-leakage contract: future RGB, future ego
poses and future boxes are used only to build supervision and never enter the
model. On the internal held-out set after $60000$ steps, absolute EPE is
$4.4385$\,m over all future queries and $3.3428$\,m for same-time queries.
Relative to a baseline that keeps each \emph{predicted} source point stationary,
the model improves moving points by $25.68\%$ but slow-moving points by only
$0.64\%$, and is $0.83\%$ worse on static points; by horizon the improvement is
$5.73\%$ at $+0.5$\,s and $12.03\%$ at $+1.0$\,s; by source distance the future
EPE is $1.93$, $3.91$ and $7.41$\,m for $0$--$20$, $20$--$40$ and $40$--$80$\,m.
Static retention under the same test geometry protocol degrades slightly relative
to its
initialisation ($0.12702$ versus $0.12418$ AbsRel, paired log CI
$[+0.00201,+0.00375]$), and $30000\rightarrow60000$ steps bought only $1.38\%$.

We deliberately keep this out of the main claims. The reported counts are query
\emph{visits} under a distributed sampler, not independent trajectories, so we do
not compute significance from them; F1 differs from its initialisation in causal
attention, label thresholds, extra steps and optimisation recipe simultaneously;
and, most importantly, the comparison baseline keeps points stationary rather
than extrapolating them.

\subsection{Negative and null results retained}

\paragraph{Adding a second corpus.} A from-scratch query-only run mixing
$0.32$ Waymo and $0.68$ NAVSIM is worse under the test geometry protocol than
the NAVSIM-only query-only continuation ($0.1242$ versus $0.1156$). Four factors changed together --- corpus mixture,
$12000\rightarrow40000$ steps, $512\rightarrow1024$ queries, and initialisation
from scratch instead of from the shared checkpoint --- and we consider the
initialisation the most likely explanation, since the from-scratch arm never
received dense supervision at all. No single-factor attribution is warranted.

\subsection{Evaluation protocol details}
\label{sec:hygiene}

Planning results are reported at full token coverage, because evaluation
failures are not random and a partial subset can bias paired gaps. Shards are
split by token hash rather than by position, since per-process dataset
enumeration is not order-stable, and aggregation indexes by token. Macro means
use a NaN-aware mean with explicit scored and failed counts; a model that fails
on hard scenes is still scored on an easier surviving subset, so failure counts
are printed beside every mean and the affected row carries its own $N$. PDMS
aggregation excludes the per-file summary row, so every planning result counts
exactly $12146$ tokens.

\end{document}